\documentclass[letterpaper, 10 pt, conference]{ieeeconf}  

\IEEEoverridecommandlockouts                              

\usepackage{amsmath,amsfonts}
\usepackage{algorithmic}
\usepackage{algorithm}
\usepackage{array}
\usepackage[caption=false,font=normalsize,labelfont=sf,textfont=sf]{subfig}
\usepackage{textcomp}
\usepackage{stfloats}
\usepackage{url}
\usepackage{verbatim}
\usepackage{graphicx}
\usepackage{cite}
\usepackage{booktabs}
\graphicspath{{Figures/}}

\usepackage{multirow}
\usepackage{threeparttable}
\usepackage{setspace}
\usepackage{makecell}

\title{\LARGE \bf
HarnessNav-0: A Generalizable Agentic Framework for Interactive Vision-Language Navigation
}

\author{Yifei Wang, Delun Li, Rui Chen, Xueyao Wei, Xiheng Yu, Qi Wang, Xingyu Chen, and Junzhi Yu}

\begin{document}

\maketitle
\thispagestyle{empty}
\pagestyle{empty}

\begin{abstract}

Interactive navigation requires agents to jointly perform perception, navigation, and interaction in partially observable and state-changing environments. However, existing navigation approaches generally assume static environments or support only limited forms of interaction, restricting their applicability to complex long-horizon tasks. This paper presents HarnessNav-0, a generalizable interactive navigation agent based on a hierarchical Agent-Skill-Robot architecture. The agent layer interprets instructions and observations, maintains a semantic topological graph, and performs progress-aware task decomposition and online replanning. The skill layer dynamically composes reusable skills, while the robot layer translates high-level skill invocations into platform-specific controls. We present extensive results, including comparisons, ablation studies, and real-world experiments. The obtained results establish HarnessNav-0 as an effective framework for long-horizon interactive navigation across diverse scenes and tasks, while achieving success rates of 34.1\% and 22.73\% on navigation-only and interactive navigation tasks in the interactive navigation benchmark, outperforming the compared models by 13.1\% and 12.57\%, respectively.

\end{abstract}

\section{INTRODUCTION}
\begin{figure*}[ht]
	\centering
	\includegraphics[width=0.8\textwidth]{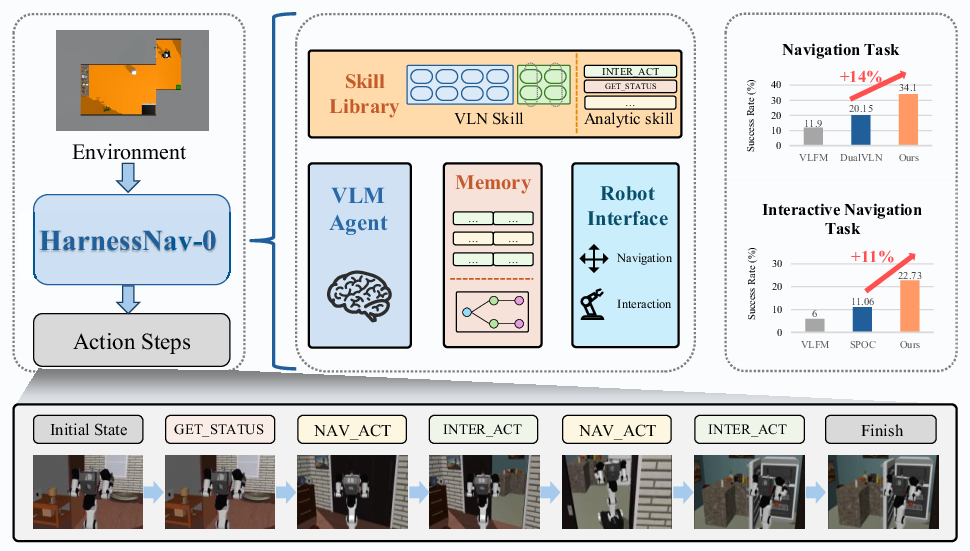}
	\caption{\textbf{Overview of HarnessNav-0}. The VLM model serves as the reasoning core, while the surrounding harness manages context, tools, state, verification, and recovery to ensure reliable and controllable task execution. The figure below illustrates a typical workflow ranging from scene perception, target navigation, and physical interaction. This framework enables HarnessNav-0 to deliver performance that surpasses current state-of-the-art (SOTA) models.}
	\label{fig1}
\end{figure*}
Vision-Language Navigation (VLN) aims to enable agents to localize themselves, explore, and reach specified goals in unknown or partially observable environments by following natural language instructions. In recent years, advances in vision-language models (VLMs) have led to substantial progress in VLN\cite{bib:wei2026ground,bib:liu2026span,bib:wang2025track}. Existing studies typically model the environment as a space with static geometric structures and semantic relationships. However, physical interactions, such as opening doors, moving obstacles, and opening containers, can alter the environment's accessibility and observability, as well as the underlying task state. Therefore, interaction is also an essential aspect to consider in navigation.

As a natural extension of conventional navigation, interactive navigation requires the agent to perform necessary physical interactions to complete a navigation task. For example, a closed door may block the path to a target region and a cabinet door or drawer may occlude a target object. Existing studies on interactive navigation primarily manipulate movable objects to recover free space, shorten navigation paths, or modify local reachability\cite{bib:wang2024interactive,bib:bi2025interactive,bib:joris2025pushing}. However, these methods typically model only specific interaction types or local accessibility. As a result, they generalize poorly across complex environments and diverse tasks. Moreover, prior studies tend to emphasize interaction capabilities while underemphasizing the navigation objective, thereby limiting their ability to address navigation-centric tasks in realistic environments.

In this paper, we propose \textbf{HarnessNav-0}, a VLN agent for generalizable interactive navigation as shown in Fig.~\ref{fig1}. Built on Vector OS Nano\cite{bib:cmu2026vector}, HarnessNav-0 employs a VLM to interpret instructions and current states jointly, completes navigation and interaction tasks, and verifies task progress, which provides a closed-loop system of perception, decision-making, and supervision. By leveraging various specialized skills, the skill layer can more comprehensively perform a range of tasks, including perception, navigation, and interaction. The resulting control commands are subsequently passed to the underlying robot layer, which provides ROS-based interfaces to enable heterogeneous robotic platforms to execute the required actions. To evaluate the proposed method, we conduct experiments on MultiNav-Bench\cite{bib:anonymous2026multinav}, which is constructed upon the MolmoSpaces\cite{bib:kim2026molmospaces} environments. The benchmark augments the original environments with interactive objects equipped with executable interfaces and varies the initial states of doors, containers, and target objects, requiring agents to jointly perform target search, path planning, and environmental interaction.

The main contributions of this work are summarized as follows.

\begin{itemize}
\item We propose \textbf{HarnessNav-0}, a generalizable agent framework for interactive navigation tasks. HarnessNav-0 adopts a hierarchical Agent-Skill-Robot architecture that integrates high-level vision-language perception and planning, composable perception and navigation skills, and low-level execution interfaces. Here, the VLM model serves as the reasoning core, while the surrounding harness skills and interfaces manage context, tools, state, and verification. This architecture enables the agent to autonomously determine and perform the physical interactions required while executing language-guided navigation tasks.
\item We introduce an instruction-progress-aware skill layer, which contains VLN skills and other analytic skills. By composing general-purpose skills, this mechanism can address diverse tasks while reducing task-irrelevant, temporally incorrect, and repetitive interactions during execution.
\item We systematically evaluate the proposed method on MultiNav-Bench under navigation and interaction tasks, along with real-world experiments on a Go2 robot. The results across simulated tasks and real-world deployment demonstrate the cross-scene and cross-task generalization capabilities of HarnessNav-0.

\end{itemize}

\section{RELATED WORKS}
\subsection{Navigation Models and Agents}
VLN aims to enable agents to localize targets, plan paths, and reach destinations in visually grounded environments by following natural language instructions. With recent breakthroughs in VLMs, embodied navigation is increasingly adopting an end-to-end paradigm centered on VLA models. JanusVLN enhances 3D spatial understanding by incorporating spatial features generated by VGGT, achieving strong performance on instruction-following tasks\cite{bib:zeng2026janusvln}. MapNav integrates a global map into the VLA model as a memory component, thereby improving performance on long-horizon navigation tasks\cite{bib:zhang2025mapnav}. Nav-R1 incorporates a GRPO-based reinforcement-learning model into a navigation VLA model and jointly optimizes CoT reasoning and action generation\cite{bib:liu2025navr1}. These studies demonstrate the rapid development of the end-to-end VLA paradigm. Nevertheless, current approaches still face several limitations, including insufficient generalization across tasks and scenes, high inference frequency and computational overhead, and low decision-making efficiency in long-horizon tasks.

Over the past few years, embodied intelligence based on agent systems has attracted increasing attention. These modular embodied agents have demonstrated superior performance on long-horizon tasks and zero-shot transfer\cite{bib:sahar2025towards}. The VLAs-as-Tools framework treats VLA models as tools within an agent, enabling efficient tool specialization and improving the agent’s ability to handle diverse tasks\cite{bib:lei2026towards}. RoboClaw enhances performance on long-horizon tasks through a coupled design at the robot-action level\cite{bib:li2026roboclaw}. Harness-VLA, in contrast, introduces a specialized VLA vocabulary to improve the model’s understanding of skills, thereby enhancing cross-task generalization\cite{bib:zhang2026harness}. However, embodied agents remain a nascent research area, and the community is still exploring a standardized design paradigm. Moreover, most existing embodied agents are developed for a single task category and lack the capability to execute tasks across different categories.
\subsection{Interaction-Centric Navigation}
Interactive navigation focuses on enabling agents to modify environmental states through physical manipulation, thereby restoring traversable space, altering path structures, or enhancing task reachability. Early research in interactive navigation primarily addressed movable obstacles to construct paths that were originally nonexistent in the scene\cite{bib:zeng2021pushing}. IN-Sight leverages RGB-D sensors for scene estimation and encodes obstacle interactivity into the map representation, thereby improving traversability in cluttered environments\cite{bib:philipp2024insight}. HRL4IN proposes a hierarchical reinforcement learning framework that trains separate objectives for different tasks, resulting in improved overall interaction success rates\cite{bib:li2019hrl4in}. Building upon this foundation, subsequent work such as CaMP has begun to investigate the environmental changes induced by the interaction process, incorporating more fine-grained factors such as causal planning\cite{bib:wang2023camp}.

In recent years, with the advancement of VLMs, an increasing number of interactive navigation approaches have begun to leverage VLMs for macro-level planning. AINav utilizes LLMs to decompose navigation tasks into tree-structured representations, achieving rapid environmental adaptation and enhanced mobility in complex environments\cite{bib:zhou2026ainav}. Chen {\em et al.} exploit the deep semantic understanding capabilities of LLMs to mitigate semantic ambiguities in navigation through multi-round human interaction\cite{bib:chen2024resolving}. Furthermore, leveraging the strong semantic-spatial perception capabilities of VLMs, several studies have explored integrated perception-interaction-navigation frameworks\cite{bib:wang2026odyssey,bib:cao2026sain}. These works demonstrate growing research interest in navigation tasks involving interaction. However, most existing research focuses on how to interact more effectively, while overlooking the fundamental nature of navigation tasks. Moreover, the interactive objects in these works are predominantly obstacles within the scene, resulting in relatively limited diversity in both interaction targets and objectives.

\section{METHODOLOGY}
\subsection{Overview of HarnessNav-0}
Interactive VLN requires an agent to jointly perform perception, navigation, and physical interaction in a partially observable environment according to a natural language instruction. Given an environment, a natural-language instruction, and the robot’s initial state, the agent must infer the task objective from a stream of visual observations and select appropriate navigation or interaction actions to satisfy the completion conditions specified by the instruction. Unlike conventional VLN, interaction actions can change not only the robot’s spatial state but also the state of the environment itself. Interactive navigation must therefore jointly account for the language goal, the robot state, environmental changes, and their effects on subsequent planning.

At time \(t\), the complete state of the environment is represented as
\begin{equation}
    \label{equ1}
    s_t=(x_t,z_t),
\end{equation}
Here, \(m_t\) records historical observations, discovered targets, and execution outcomes, whereas \(p_t\) describes the language subgoals that have been completed, are currently being executed, or remain pending. After the agent produces an action output, the system updates its internal state using the new observation \(o_{t+1}\), robot state \(x_{t+1}\), and execution feedback \(f_{t+1}\),
\begin{equation}
    \label{equ2}
    h_{t+1}=\mathcal{U}\left(h_t,o_{t+1},x_{t+1},f_{t+1}\right),
\end{equation}
where \(\mathcal{U}(\cdot)\) denotes the memory and task-progress update process. This formulation characterizes the state-update process of an agent operating in an interactive navigation scenario.

\begin{figure*}[ht]
	\centering
	\includegraphics[width=0.8\textwidth]{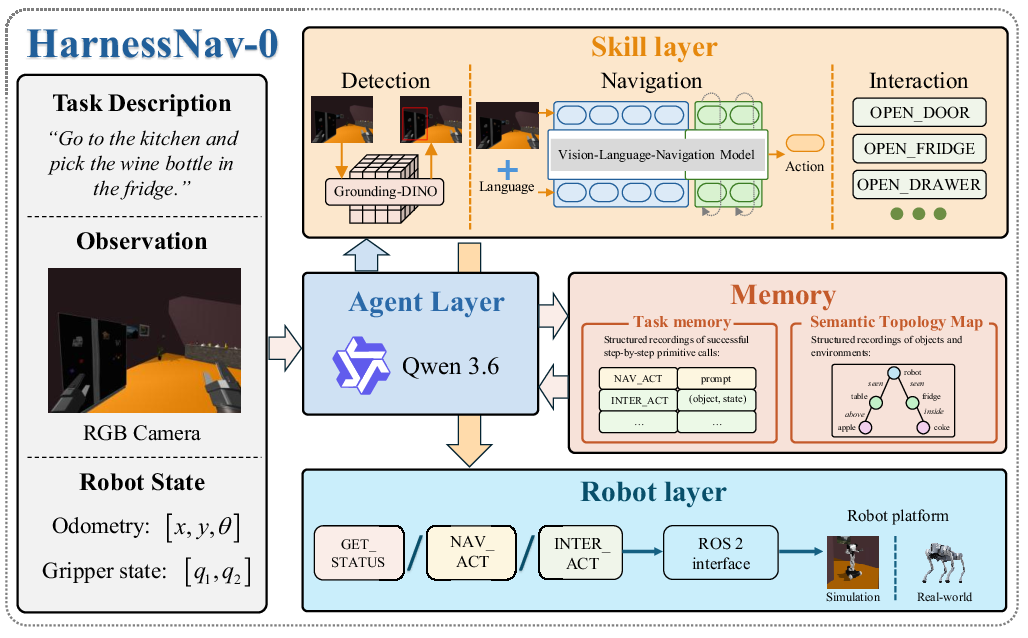}
	\caption{\textbf{Detailed architecture of HarnessNav-0}. Given natural language instructions, visual observations, and the robot state, the agent layer uses a VLM to ground the instructions and reason about the scene, then decomposes the task into subtasks. The skill layer provides composable tools and sends high-level skill commands to the robot layer through a unified interface. The ROS 2-based robot interface converts skill commands into executable controls for both the simulation environment and the physical robots. The execution results are returned to the agent layer to verify the environmental state, update command progress, and trigger re-planning, thereby forming a closed-loop interactive navigation process.}
	\label{fig2}
\end{figure*}

The overall architecture of HarnessNav-0 is illustrated in Fig.~\ref{fig2}. Built on Vector OS Nano, HarnessNav-0 adopts a tri-layer Agent–Skill–Robot architecture. The agent layer incorporates the Qwen 3.6 LLM\cite{bib:yang2025qwen} to handle natural language understanding, task decomposition, and skill orchestration. Upon receiving a task, the agent jointly analyzes the instruction, current observations, and historical execution information, and decomposes the long-horizon task into interdependent subtasks. These subtasks are then executed by various specialized skills, and their progress is managed by the agent. When skill execution fails or the environment state changes, the agent updates the task progress and replans the subsequent steps.

The skill layer encapsulates different functionalities as composable tools with a unified invocation interface. The agent layer only needs to specify the skill name, target entity, and execution requirements, without directly generating joint trajectories or velocity commands for the robot. Perception skills return target categories, spatial locations, and interaction states. Navigation skills drive the robot to the target region. Interaction skills operate doors, fridges, and other environmental entities.

The robot layer is built on ROS 2 and provides execution interfaces for both the simulation environment and physical robots. For each high-level skill invocation, the robot layer converts the request into corresponding commands through robot-specific adapters, and returns the sensor observations and skill outcomes to the upper layer. The semantics of high-level skills remain consistent between different robots, while the low-level control process is implemented by the corresponding embodiment adapter. Consequently, HarnessNav-0 can transfer the same commands to robot platforms with different locomotion and manipulation capabilities without modifying the high-level task logic.

Through this process, HarnessNav-0 establishes a closed loop of perception, decision-making, execution, verification, and replanning. By combining high-level task reasoning, composable skills, and embodiment adaptation interfaces, it enables interactive navigation across diverse scenes, tasks, and robot platforms.
\subsection{Agent Layer}
The agent layer is responsible for natural language instruction understanding, task decomposition, skill selection, and online replanning. Given a natural language instruction, the agent first identifies the instruction and observation. Then it converts the long-horizon task into a set of semantic subgoals with explicit execution conditions and completion criteria.

To establish correspondences between language goals and scene entities, and inspired by~\cite{bib:zhang2026osmag}, a semantic topological graph \(\mathcal{G}_t\) is constructed in agent layer, from a stream of egocentric observations. The graph represents the robots, rooms and other stuffs as nodes, and uses spatial adjacency and containment as edges. Each interactive entity is additionally associated with its category, spatial location, current state, supported operations, and state-estimation confidence. Rather than being constructed once, the semantic topological graph is continuously updated as the robot explores, navigates, and interacts with the environment.

When the robot discovers a new room or target object, the agent layer adds the corresponding entity and its relations to \(\mathcal{G}_t\). After the robot performs operations such as opening a door, opening a container, or moving an obstacle, the system updates the affected connectivity, visibility, and reachability relations based on the new observations. By explicitly maintaining environmental relations, the agent can perform target search and subsequent planning using global scene information, rather than relying solely on local visual similarity.

The agent layer also maintains the execution progress of the language instruction. Each subgoal is assigned with pending, in progress, completed, or failed states. The corresponding state is updated according to skill feedback and newly observed environmental changes. The current task state can be summarized as
\begin{equation}
    \label{equ3}
    p_t=(p_t^{\mathrm{done}},p_t^{\mathrm{current}},p_t^{\mathrm{pending}}),
\end{equation}
where \(p_t^{\mathrm{done}}\), \(p_t^{\mathrm{current}}\), and \(p_t^{\mathrm{pending}}\) denote the completed, currently executing, and pending subgoals, respectively. Based on \(L\), \(\mathcal{G}_t\), \(p_t\), and the current robot state, the Agent generates the next subtask and its corresponding skill-invocation parameters. If skill execution fails, the target state changes, or new observations contradict the current plan, the Agent updates the semantic topological graph and instruction progress, and regenerates the subsequent plan.

\subsection{Skill Layer}
The skill layer encapsulates the capability of the robot into a set of composable skills with unified interfaces, serving as an intermediate layer between high-level semantic decisions and low-level robot execution. Each skill specifies a skill name, input parameters, execution conditions, control procedure, and termination criteria. The agent layer only needs to specify the skill required by the current task and the associated target information, while the skill Layer organizes sensor data, invokes the corresponding control modules, and returns structured execution results.

According to functionality, the skills in HarnessNav-0 are divided into perception skills, navigation skills, and interaction skills. Perception skills are primarily implemented using Grounding-DINO\cite{bib:liu2024grounding} and are used to interpret the current scene and extract task-relevant information, including scene parsing, target-object detection, target localization, room recognition, door or container state estimation, and target-visibility assessment. Navigation skills consist of Vision-Language  Navigation and A* algorithm. VLN is implemented using OneRING navigation\cite{bib:eftekhar2024one},and A* serves as fallback  local path planning. Interaction skills modify the environmental state through operations such as opening or closing doors, operating refrigerators and drawers, pushing obstacles, and verifying whether the interaction produces the intended effect.

The outputs of perception skills include not only category labels but also target locations, spatial relations, state estimates, and confidence scores. These outputs are used to update the semantic topological graph in the Agent Layer. The endpoint of a navigation skill is not restricted to the final target location; it may also be an execution pose that satisfies the requirements of a subsequent interaction, such as an operable position in front of a door or a suitable observation position in front of a refrigerator. Interaction skills must return both control-execution results and environmental-state feedback to determine whether the target entity has changed as expected and whether the subsequent subtask is executable.

To support skill reuse and cross-task composition, the Skill Layer adopts a unified skill representation,
\begin{equation}
    \label{equ4}
    \mathcal{S}_j=(\mathrm{name}_j,\mathrm{input}_j,\mathrm{precond}_j,\mathrm{execute}_j,\mathrm{feedback}_j),
\end{equation}
where \(\mathrm{name}_j\) denotes the skill name, \(\mathrm{input}_j\) denotes the skill input parameters, \(\mathrm{precond}_j\) denotes the execution preconditions, \(\mathrm{execute}_j\) denotes the skill execution procedure, and \(\mathrm{feedback}_j\) denotes the feedback returned after skill execution. This unified interface allows different types of skills to be flexibly composed according to the language task, while shielding the Agent Layer from the details of joint control, velocity control, and sensor communication on different robot platforms.

In a specific task, multiple skills can be composed according to the current subgoal. For example, given an instruction that requires opening a door and searching for a target object, the system can sequentially invoke a perception skill to localize the door, a navigation skill to reach an operable position, an interaction skill to open the door, and another perception skill to identify the newly exposed target object. Skills are connected through structured feedback, enabling long-horizon tasks to be completed progressively as a sequence of short-horizon and verifiable skills.

\subsection{Robot Layer}
The robot layer forms the lowest level of HarnessNav-0 and converts the high-level skill invocations produced by the skill layer into executable control commands for the robot. Built on ROS 2, this layer provides unified communication and execution interfaces that decouple task-level decisions in the agent layer from the motion control, sensor acquisition, and state feedback of individual robot platforms. From the perspective of the upper layers, the robot only needs to respond to semantically defined skill invocations, such as navigating to a target location, approaching an interactive object, or executing a specified operation, without exposing platform-specific control differences.

The robot layer first parses each skill invocation and selects the corresponding execution adapter according to the robot embodiment, sensor configuration, and available control capabilities. For robot \(r\), a high-level skill invocation is converted into low-level control commands through an embodiment-specific adaptation function,
\begin{equation}
    \label{equ5}
    u_{t:t+\Delta}^{(r)}=\Psi_r\left(k_t,\eta_t,\xi_t^{(r)}\right),
\end{equation}
where \(k_t\) denotes the current skill, \(\eta_t\) denotes the skill parameters, \(\xi_t^{(r)}\) denotes the state and sensor information of robot \(r\), \(\Psi_r(\cdot)\) denotes the execution adapter for the corresponding robot, and \(u_{t:t+\Delta}^{(r)}\) denotes the low-level control commands generated during skill execution. Different robots may employ different motion-control schemes while exposing the same high-level skill interface to the agent layer.

In the simulation environment, the robot layer connects to simulator through ROS 2 interfaces and converts skills into executable locomotion and manipulation behaviors for the simulated robot. The simulation interface also receives visual observations, robot poses and target states from the environment and passes them to the upper layers. In this way, HarnessNav-0 can execute the same skill invocations across scenes with different room layouts, obstacle configurations, and interactive-object states.

For real-world robots, the robot layer provides embodiment-specific interfaces. These platforms differ in locomotion modes, sensor configurations, and executable action spaces; therefore, the same high-level skill must be translated into different low-level execution procedures according to the robot embodiment. Since the semantic interfaces of task-level skills remain unchanged, the agent layer and skill layer do not need to be redesigned for each robot platform.

Through unified ROS 2 execution interfaces and robot-specific adapters, HarnessNav-0 separates high-level language reasoning, composable skills, and low-level robot control. This design allows the same agent and skill logic to be reused across simulated and real-world robots, while providing an extensible interface for future deployment on additional robot embodiments.

\subsection{Interaction Navigation Execution}
HarnessNav-0 adopts a feedback-driven closed-loop execution scheme that progressively converts natural-language instructions into executable perception, navigation, and interaction skills. The whole process is illustrated in Fig.~\ref{fig2}. First, the agent Layer semantically parses the input instruction, extracts the task objective, target entities, and potential interaction requirements, and decomposes the complex instruction into multiple ordered goals. The Agent then determines whether the current observations provide sufficient scene information for the next decision. If the target has not yet been discovered, the system prioritizes perception or exploration skills, or the agent proceeds directly to navigation or interaction planning.

The agent next selects an appropriate navigation skill according to the current goal and moves the robot to the target region or an interaction-ready pose. If the robot has not reached the designated location, the agent adjusts the navigation target or invokes a local navigation skill again based on the execution feedback. When the semantic topological graph and current task-progress state indicate that environmental interaction is necessary to complete the goal, the agent invokes the corresponding interaction skill. The skill layer passes the interactive object, operation type, target state, and termination conditions to the Robot Layer, which then executes operations such as opening a door or cabinet and pushing an obstacle.

Finally, the agent determines whether the task is complete based on the updated task progress. If unfinished goals remain, the system selects candidate skills again and generates the next invocation. If an environmental change invalidates the original route, the agent plans again using the updated semantic topological graph. Once all goals satisfy their completion criteria, the current episode is terminated, and the system outputs a task-completion status.
\section{EXPERIMENTS}
\subsection{Experiment Setup}
We evaluate the navigation and interactive navigation capabilities of HarnessNav-0 on MultiNav-Bench, which provides 3,000 ObjectGoal episodes spanning diverse scenes with rooms, furniture, doors, containers, and other manipulable entities, and supports room-to-room navigation and interaction tasks. It further extends the interactive-object interfaces from the MolmoSpaces, allowing the robot to perform task-relevant operations such as opening doors and containers. All methods are evaluated using identical initial conditions. For navigation-only tasks, we primarily report the success rate (SR). For interactive navigation tasks, in addition to SR, we report the success weighted by path length (SPL), interaction success rate (ISR), interaction precision (IP), and total cost. ISR measures whether all interactions required by a task are completed, whereas IP evaluates the correctness of interactive-object selection, interaction timing, and skill execution. Total Cost jointly accounts for the traveled distance, number of skill invocations, incorrect interactions, repeated interactions, and penalties incurred by task failure.

\subsection{Comparison Experiment}
\begin{figure*}[ht]
	\centering
	\includegraphics[width=0.8\textwidth]{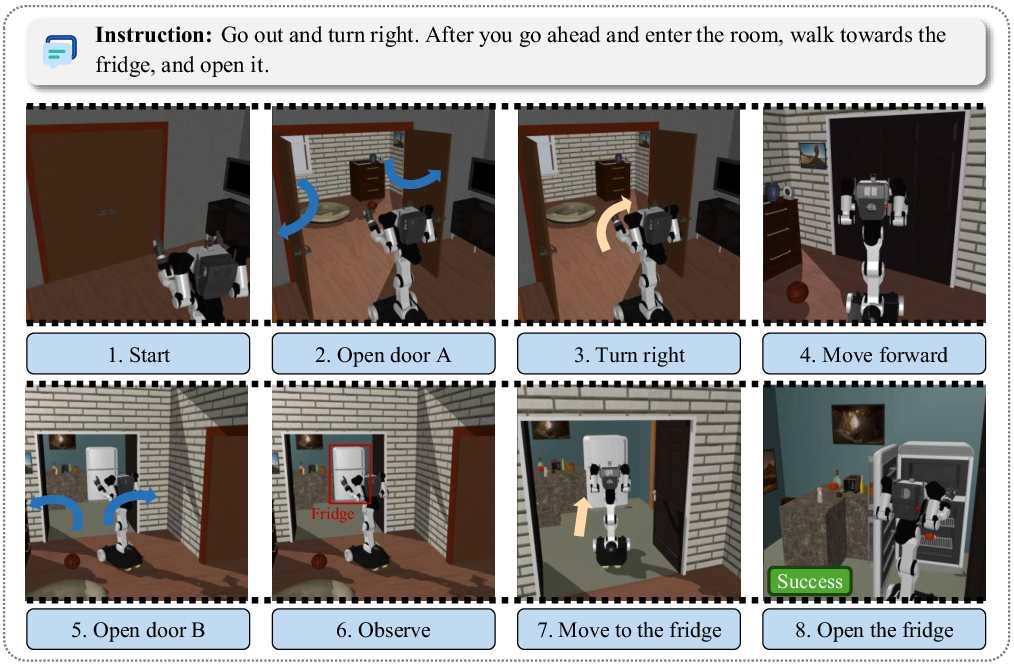}
	\caption{A typical interactive navigation process for HarnessNav-0 in the simulation environment.}
	\label{fig3}
\end{figure*}

To validate the overall effectiveness of HarnessNav-0, we compare it with several representative navigation methods on both navigation-only and interactive navigation tasks. All methods are evaluated using the same scenes and initial robot states. Notably, only HarnessNav-0 supports active physical interaction. Therefore, in the interactive navigation experiments, these models can execute only navigation actions and cannot interact with the environment. We treat them as navigation-only baselines to investigate the contribution of interaction capabilities to task-completion performance.

We first evaluate the fundamental navigation capability of HarnessNav-0 on navigation-only tasks. The compared methods include DualVLN\cite{bib:wei2026ground}, whose results are reported by MolmoSpaces, as well as OneMap\cite{bib:busch2025one}, VLFM\cite{bib:yokoyama2024vlfm} and SPOC\cite{bib:Ehsani2024spoc}, which we evaluate independently. As shown in Table~\ref{tab1}, HarnessNav-0 achieves a success rate of 34.1. Compared with DualVLN, HarnessNav-0 improves the success rate by 13.1 percentage points, indicating that its agent layer can effectively interpret language-specified goals and generate navigation plans suited to the current scene. Moreover, HarnessNav-0 retains competitive navigation performance when its interaction capabilities are disabled, suggesting that the improvements observed in subsequent interactive navigation experiments cannot be attributed solely to stronger fundamental locomotion capabilities.
\begin{table}[htbp]
\centering
\begin{threeparttable}
\caption{Comparison results in navigation tasks.}
\label{tab1}
\begin{tabular}{c c c}
\toprule
\textbf{Method} & \textbf{SR$\uparrow$} & \textbf{Native Domain}\\
\midrule
OneMap\cite{bib:busch2025one} & 4.00 & Habitat-HM3D\\
VLFM\cite{bib:yokoyama2024vlfm} & 11.90 & Habitat (multi-scene)\\
SPOC\cite{bib:Ehsani2024spoc} & 20.15 & AI2-THOR/ProcTHOR\\
DualVLN$^{\dag}$ \cite{bib:wei2026ground} & 21.0 & Habitat-HM3D\\
\textbf{HarnessNav-0 (Ours)} & 34.1 & Molmospaces-MuJoCo\\
\bottomrule
\end{tabular}
\begin{tablenotes}
\footnotesize
\item[$^{\dag}$] Results from the MolmoSpaces leaderboard.
\end{tablenotes}
\end{threeparttable}
\end{table}

We subsequently evaluate the interactive navigation capabilities of all methods in MultiNav-Bench. The evaluation includes tasks requiring no interaction, a single interaction, or multiple sequential interactions. Table~\ref{tab2} summarizes the interactive navigation results. The results demonstrate that the complete agent–skill–robot architecture of HarnessNav-0 can dynamically select and compose perception, navigation, and interaction skills. Although other methods may successfully navigate to the vicinity of a door or container, they cannot interact with the environment to achieve goals. Consequently, their performance degrades substantially on interactive navigation tasks, whereas HarnessNav-0 maintains SOTA performance.

\begin{table}[htbp]
\centering
\caption{Comparison results in interactive navigation tasks.}
\label{tab2}
\begin{tabular}{c c c c c c}
\toprule
\textbf{Method} & \textbf{SR$\uparrow$} & \textbf{SPL$\uparrow$} & \textbf{ISR$\uparrow$} & \textbf{IP$\uparrow$} & \textbf{Cost$\downarrow$}\\
\midrule
OneMap\cite{bib:busch2025one} & 2.02 & - & - & - & -\\
VLFM\cite{bib:yokoyama2024vlfm} & 6.00 & - & - & - & -\\
SPOC\cite{bib:Ehsani2024spoc} & 10.16 & - & - & - & -\\
\shortstack{\textbf{HarnessNav-0}\\\textbf{(Ours)}} & 22.73 & 22.72 & 12.33 & 35.7 & 6.59\\
\bottomrule
\end{tabular}
\end{table}

Fig.~\ref{fig3} further illustrates the execution trajectory of a representative task. The robot first localizes and opens the door blocking its path, subsequently navigates to the kitchen and opens the refrigerator, and finally performs another perception step to locate the target object. This example intuitively demonstrates that HarnessNav-0 can decompose a language instruction into multiple subgoals and complete the entire interactive navigation task through skill invocation and state feedback. Overall, the agent-based interactive navigation framework not only achieves strong performance on conventional navigation tasks, but also effectively solve navigation tasks that require physical interaction with the environment.

\subsection{Ablation Experiment}
\begin{figure*}[ht]
	\centering
	\includegraphics[width=0.8\textwidth]{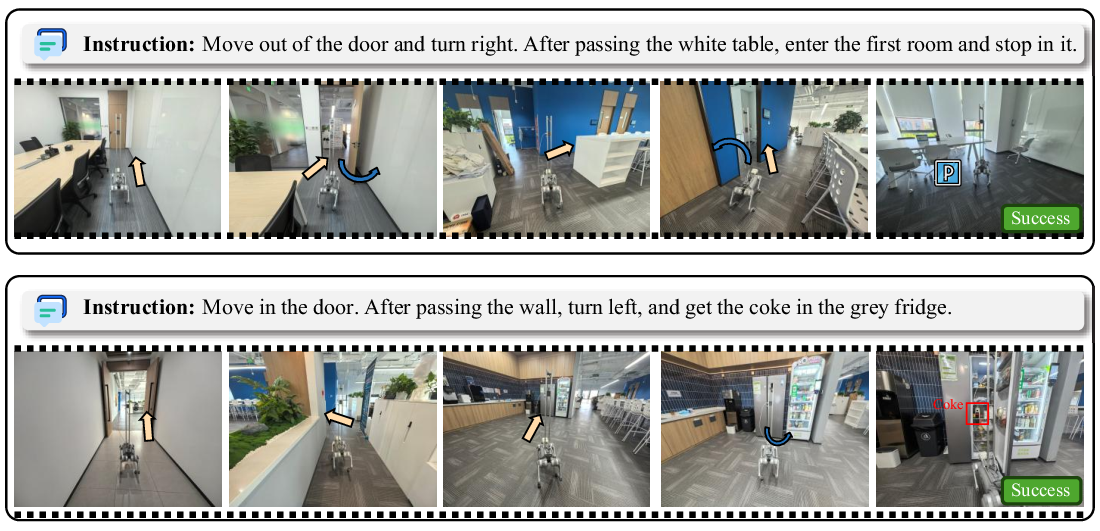}
	\caption{Two video snapshots of real-world experiments for HarnessNav-0 using Unitree Go2.}
	\label{fig4}
\end{figure*}
In order to analyze the contributions of high-level task planning and skill invocation in HarnessNav-0, we design two ablation variants, denoted as agent using A* and VLN only. All three methods are evaluated using identical scenes and initial robot states. In the former trial, the agent identifies the current task objective, and A* is used to plan a path from the current position to the target location. In contrast, the VLN-only variant directly generates navigation actions from the natural language instruction and current visual observation.

\begin{table}[htbp]
\centering
\caption{Ablation results in interactive navigation tasks.}
\label{tab3}
\begin{tabular}{c c c c c c}
\toprule
\textbf{Method} & \textbf{SR$\uparrow$} & \textbf{SPL$\uparrow$} & \textbf{ISR$\uparrow$} & \textbf{IP$\uparrow$} & \textbf{Cost$\downarrow$}\\
\midrule
Baseline & 22.73 & 22.72 & 12.33 & 35.70 & 6.59\\
w/o VLN & 11.92 & 11.92 & 4.41 & 34.67 & 7.00\\
w/o Agent & 19.82 & - & - & - & -\\
\bottomrule
\end{tabular}
\end{table}

Table~\ref{tab3} presents the ablation results for three methods. It can be noted that the agent can decompose the task to a certain extent. However, A* primarily plans geometric paths in a fixed environment and cannot account for environmental state changes caused by physical interactions. Moreover, the VLN-only variant exhibits a stronger planning capability in response to scene changes but cannot physically interact with the environment. In contrast, HarnessNav-0 dynamically selects perception, navigation, or interaction skills according to the current language subgoal and semantic topological graph.

\subsection{Real-World Experiment}

To evaluate the real-world deployability of HarnessNav-0, we conduct experiments using a Unitree Go2 robot. The robot is equipped with an Intel RealSense D435i camera to acquire egocentric RGB observations. HarnessNav-0 is deployed on a server equipped with an NVIDIA RTX 4090 GPU and communicates with the Go2 through ROS 2. We evaluate two real-world navigation tasks involving environmental interaction in indoor scenes. Since the Go2 is not equipped with a suitable manipulator, the system displays the required interaction action on a screen, and a human operator performs the corresponding physical interaction.

Video snapshots of the experiment are shown in Fig.~\ref{fig4}, and both tasks are completed. These experiments demonstrate that HarnessNav-0 not only achieves SOTA performance in simulation but also completes specified tasks in real-world environments. These results demonstrate the deployment potential of HarnessNav-0 for real-world interactive navigation, including human-assisted interaction when direct robotic manipulation is unavailable.

\section{CONCLUSION}

This paper presented HarnessNav-0, an embodied navigation agent with a hierarchical Agent–Skill–Robot architecture. The Agent Layer interprets language and visual inputs, maintains a semantic topological graph, and performs progress-aware task decomposition and decision-making. The Skill Layer provides composable perception, navigation, and interaction skills, while the ROS 2-based Robot Layer translates skill invocations into robot-specific controls.

Future work will extend the capability of HarnessNav-0. First, we will introduce a broader range of object-manipulation skills and longer compositional instructions. Second, the modeling of perceptual uncertainty, interaction failures, and dynamic environmental changes will be further improved. Finally, we will expand real-world experiments across diverse environments and robot embodiments.

\addtolength{\textheight}{-12cm}   





\end{document}